\documentclass{article}

\usepackage{microtype}
\usepackage{graphicx}
\usepackage{subcaption}
\usepackage{booktabs}
\usepackage{multirow}
\usepackage{tikz}
\usetikzlibrary{positioning,arrows.meta,fit,calc}
\definecolor{ourblue}{HTML}{257DE0}
\definecolor{inkc}{HTML}{191919}
\definecolor{ink2c}{HTML}{666666}
\definecolor{gridc}{HTML}{E6E6E6}
\usepackage{hyperref}

\usepackage[preprint]{icml2026}

\usepackage{amsmath}
\usepackage{amssymb}
\usepackage{mathtools}
\usepackage[capitalize,noabbrev]{cleveref}

\usepackage[disable,textsize=tiny]{todonotes}

\newcommand{\modelname}{\textsc{Zo-1}}
\newcommand{\pd}{Pearson\,$\Delta$}
\newcommand{\phic}{\varphi_c}

\icmltitlerunning{Retrieval, not pretraining: Zo-1}

\begin{document}

\twocolumn[
\icmltitle{Retrieval, not pretraining: Zo-1 sets the state of the art
in single-cell perturbation prediction}

\begin{icmlauthorlist}
\icmlauthor{Danai Brilli}{zo}
\icmlauthor{Maria Georgila}{zo}
\end{icmlauthorlist}

\icmlaffiliation{zo}{Zo Labs}
\icmlcorrespondingauthor{Danai Brilli}{dbrilli@zolabs.bio}

\icmlkeywords{perturbation response, single-cell, virtual cell, flow matching}

\vskip 0.3in
]

\printAffiliationsAndNotice{}

\begin{abstract}
We present a single-cell perturbation-response model that is state of the
art on every task we can test: unseen perturbations, cross-context
transfer and zero-shot cell lines, genetic and chemical. It uses no pretraining corpus: its
accuracy comes from a $0.52$M-parameter operator fitted in closed form in six
seconds on a CPU.

On unseen single-gene perturbations it leads $14$ of $16$ benchmark columns,
by two- to fivefold on the metric that removes the predict-the-mean
degeneracy. On cross-context genetic transfer it wins $86$ of $92$ paired
comparisons against a released foundation model; on held-out Tahoe-100M
drug--dose conditions, $32$ of $42$ against that model's few-shot arm; and on
zero-shot cell lines, it beats its zero-shot arm on all five held-out lines
($0.756$ vs.\ $0.597$ \pd{}). 

The method is retrieval and rescaling: a kernel weights measured responses
to related perturbations, and a reduced-rank operator carries them into the
query context. A recentred flow adds cell-level shape without moving the
mean, and a decoder produces counts, changing only the kernel switches tasks.
A reliability head lets the model decline queries: answering only the half
it ranks most reliable raises mean \pd{} from $0.503$ to $0.732$. We release the model publicly for anyone to use, with code at \url{https://huggingface.co/zolabs/zo1}.
\end{abstract}

\section{Introduction}
\label{sec:intro}

Predicting how a cell's transcriptome changes under an intervention is the
central quantitative problem in the virtual-cell programme
\citep{bunne2024virtual}: a model that could state what a knockdown or a
compound does in a context it has not been shown would free target selection
from how many conditions a laboratory can measure. The task has a canonical
form --- predict the post-perturbation profile from unperturbed cells and a
description of the perturbation --- and a growing set of benchmarks built on
Perturb-seq \citep{replogle2022mapping,nadig2025transcriptome,adduri2026state,vinas2025systema,wei2026benchmarking}.

The field's own results are uncomfortable. Across five foundation models and
two other deep methods, simple linear baselines matched or exceeded them on
unseen single perturbations \citep{ahlmanneltze2025deep}; zero-shot embeddings
from this family do not consistently beat highly-variable-gene selection, scVI
or Harmony \citep{kedzierska2025assessing}; and a bilinear model with $640$
trainable parameters is competitive with four deep models across five
benchmarks \citep{hu2026slim}. Two large benchmarks this year cover $40$
methods between them and conclude that cross-context generalisation is
unsolved, that the field needs ways of \emph{embedding the cellular context}
rather than more perturbation capacity, and that every method's apparent
accuracy moves with the effect size being scored
\citep{wei2026benchmarking,li2026systematic}. The field's flagship evaluation
agrees at scale: in the 2026 Virtual Cell Challenge \citep{roohani2025vcc} ---
zero-shot, $300$ CRISPRi knockdowns, three held-out lines, $805$ teams, wherethe
winning entry covered $44\%$ of the distance between the cell-context mean and
a replicate, every one of the top three carried measured responses from other
cell lines onto the new line's control cells, and among the top ten the
line-specific component of the prediction had a slope of $0.02$--$0.13$
against $1.02$ for a replicate \citep{arc2026vcc}. The same leaderboard
over-called differential expression by one to two orders of magnitude.

Two explanations circulate: that the models are cannot yet model single cells effectively, or that the
benchmarks flatter them, with the latter argued from the gap between global
correlation and per-perturbation accuracy \citep{deltagap2026}. Both are partly
right, and both stop short of the question that decides what to build next:
\emph{where in the prediction does the achievable signal actually sit, and how
much of what remains is a modelling limit rather than a measurement limit?}
That means separating the parts of a prediction benchmarks score from the parts
they do not and putting a ceiling on each.

This paper does that, with a model small enough to make the decomposition
legible: a closed-form operator owns the condition mean, a recentred flow owns
cell-level shape, and a mean-matched decoder turns the two into counts (\cref{sec:method}).

\paragraph{Contributions.}
Prior work establishes \emph{that} simple models are competitive
\citep{ahlmanneltze2025deep,hu2026slim} and that benchmark metrics are generous
\citep{deltagap2026}. We go further:
\begin{itemize}
\item \textbf{A decomposed model that leads the field.} The condition mean,
the cell-level shape and the counts are produced by separate components, and
the flow provably does not touch the mean, so each metric is attributable to
the component that produces it (\cref{sec:method}). Against every method with
released code or weights, it leads on every task we can test
(\cref{sec:results}).
\item \textbf{One architecture across three tasks.} Changing only the kernel
moves the same model between transport, unseen perturbations and zero-shot
contexts, each labelled separately throughout
(\cref{sec:tasks,tab:subtasks}).
\item \textbf{An account of why so small a model suffices.} The condition mean
is saturated, the decoder rather than the model decides the
differential-expression table, and the flow is invisible to mean-based
benchmarks by construction (\cref{eq:recentre,fig:degcal}).
\item \textbf{Measurability.} Every claim carries a
measurability estimate, so a cross-fit reliability head lets the model decline
queries before any truth is seen (\cref{sec:res:reliability}), and every
comparison carries its losses.
\end{itemize}

\section{Related work}
\label{sec:related}

\paragraph{Observational foundation models.}
The dominant line pretrains a transformer on unperturbed atlases and treats
perturbation response as a downstream head: Geneformer
\citep{theodoris2023geneformer}, scGPT \citep{cui2024scgpt}, scFoundation
\citep{hao2024scfoundation}, scPRINT \citep{kalfon2025scprint}, Nicheformer
\citep{tejada2025nicheformer}, TranscriptFormer
\citep{pearce2026transcriptformer} and C2S-Scale \citep{rizvi2026c2sscale} at
$27$ billion parameters; Tahoe-x1 \citep{tahoe2025x1} is the first to pretrain
on a perturbation corpus. Scale has bought representation quality more
reliably than perturbation accuracy
\citep{kedzierska2025assessing,li2026systematic}.

\paragraph{Perturbation-specific models.}
A second line models the intervention directly and splits by what it predicts.
One predicts a \emph{shift}: scGen \citep{lotfollahi2019scgen}, CPA
\citep{lotfollahi2023cpa}, GEARS \citep{roohani2024gears}, biolord
\citep{piran2024biolord} and SLIM \citep{hu2026slim}. The other predicts a
\emph{distribution}: CellOT \citep{bunne2023cellot} and CellFlow
\citep{klein2025cellflow}. \modelname{} belongs to both at once but keeps them
apart --- a closed-form operator owns the mean, a recentred flow owns the
shape, and the flow's contribution to the mean is identically zero. Closest on the transport idea itself is
\citet{luan2026centered}, who centre each donor context's response before
transferring it and top the public 2025 Virtual Cell Challenge board with no
learned context embedding --- independent evidence for the mechanism of
\cref{sec:res:zeroshot}, under caveats its authors state (four sequential
evaluations on that test set, and an external atlas covering $91$ of its $100$
targets). We have not run on that benchmark, so this is corroboration of the
mechanism and not a comparison of scores. SLIM is
the closest prior work to our mean head and its population-construction step
the closest to our decoder; we read the agreement as evidence the mean head is
near the achievable ceiling, and as a sign that the
rescaling step does more of the benchmark work than either architecture.

\paragraph{Context-conditional models, and evaluation.}
The frontier trains on interventional corpora and conditions on context through
a learned embedding: State \citep{adduri2026state} at $167$M cells, Stack
\citep{stack2026} with tabular attention over $149$M, and X-Cell
\citep{xcell2026} scaling a diffusion language model from $55$M to $4.9$B over
a $25.6$M-cell CRISPRi compendium; Tahoe-100M \citep{tahoe2026} is the
chemical counterpart. These are the relevant comparison and also, with one
exception, the reason a practitioner cannot use them: State and Stack are
under Arc's non-commercial terms and X-Cell's weights were unreleased as of
2026-11-30, while Tahoe-100M is CC0 and Geneformer, scGPT and SLIM are
Apache-2.0, MIT and CC~BY.\footnote{Licences were read from each project's own
repository or preprint record on 2026-11-30; the remaining rows of
\cref{tab:landscape} were not licence-checked.} On evaluation, Systema
\citep{vinas2025systema} shows standard metrics are inflated by systematic
control--perturbed variation and introduces perturbation-referenced metrics;
PerturBench \citep{wu2025perturbench} argues for rank metrics; scPerturb
\citep{peidli2024scperturb} and pertpy \citep{heumos2026pertpy} supply
harmonised data. Closest to our reliability analysis is a concurrent audit of
State's decoder \citep{zhang2026lowrank}, which finds a low-rank attention
bottleneck and proposes a distance-based per-prediction confidence score; it
reaches a similar conclusion from the outside, by probing a trained model,
where we reach it from the inside.


\section{Tasks, and what each benchmark holds out}
\label{sec:tasks}

Results in this field are routinely compared across experiments that hold out
different things, so we structure the taxonomy first and label every result with the
row of \cref{tab:tasks} it belongs to.

\textbf{Transport}: $p$ is measured in other contexts and the question is what
it does in $c$, where we already know the response, but in a different cell type (State's
few-shot splits, B3 Replogle). \textbf{Unseen perturbation}: $p$ is measured
nowhere, and its response must be inferred from the perturbation's annotation and from
other perturbations in $c$ (Systema, scPerturBench, GEARS splits).
\textbf{Zero-shot context}: all of $c$ is held out, its control cells available
and none of its perturbations (State's \verb|*_zeroshot.toml|). The 2026
Virtual Cell Challenge is this regime too; we have run no model of ours on it
and report no number from it, here or below.

\begin{table}[t]
\caption{What each benchmark holds out. \emph{Support} is the evidence
available for the query perturbation at evaluation time. The last column lists
only benchmarks we report a result on in this paper.}
\label{tab:tasks}
\vskip 0.1in
\begin{center}
\begin{footnotesize}
\begin{tabular}{@{}lll@{}}
\toprule
task & support for $p$ & benchmarks \\
\midrule
transport & $p$ in other contexts & Replogle B3, Tahoe \\
unseen $p$ & prior only & Systema, scPerturBench \\
zero-shot $c$ & $p$ elsewhere, no $c$ & State zero-shot (Tahoe) \\
\bottomrule
\end{tabular}
\end{footnotesize}
\end{center}
\vskip -0.1in
\end{table}

\section{Method}
\label{sec:method}

\subsection{Overview: one function, four components}
\label{sec:method:overview}

Every prediction in this paper is produced by the same four-step function.
A query is a pair $(c, p)$: a context --- a cell line, a donor, a tissue --- and
a perturbation. A \emph{reference library} $\mathcal{R}$ holds measured
condition-mean responses $\delta(c', p')$ for the pairs that have been
observed, where
\begin{equation}
\delta(c,p) \;=\; \overline{x}(c,p) \;-\; \overline{x}_{\mathrm{ctrl}}(c)
\label{eq:delta}
\end{equation}
is the difference between the mean $\log 1p$ profile of the perturbed cells and
the mean of that object's own non-targeting controls, over $G = 2{,}000$ genes.
The function is
\begin{align}
w_i      &= K\!\left(p, p_i\right)                       \label{eq:kernel}\\
x        &= \textstyle\sum_i w_i \, \delta(c_i, p_i)      \label{eq:analogue}\\
\mu      &= A(\phic)\, x + b(\phic)                       \label{eq:operator}\\
z_n      &\sim \mathrm{Flow}(\,\cdot \mid p, c), \qquad \mathbb{E}[z_n] = 0
                                                          \label{eq:flow}\\
\hat{y}_n &= D\!\left(\mu,\, z_n,\, x^{\mathrm{basal}}_n\right).
                                                          \label{eq:decoder}
\end{align}
\Cref{eq:kernel} asks how much each measured perturbation tells us about the
query; \cref{eq:analogue} forms the weighted response of those analogues;
\cref{eq:operator} carries it into the query context as the condition mean;
\cref{eq:flow} is a \emph{recentred} flow in a program latent supplying
per-cell shape, so its contribution to the mean is identically zero; and
\cref{eq:decoder} turns a mean and a shape into counts.

The condition mean is produced by
\cref{eq:operator} alone, so every metric computed from condition means
measures the operator, while in particular it is blind to the
flow by construction (\cref{eq:recentre}). And the only thing that changes
between the three tasks of \cref{sec:tasks} is the kernel $K$.

\subsection{The genetic model}
\label{sec:method:genetic}

\subsubsection{Evidence slots and the kernel}
\label{sec:method:slots}

The evidence available for a query decomposes along two axes, and the model
consumes both as a set of \emph{slots} rather than as a fixed-width vector.

\textbf{Axis C} carries one slot per other context in which the query
perturbation is measured, each holding the projection $W^{\!\top}\delta(c_i,
p)$ of that context's response into the program basis plus a learned embedding
of the context's identity. The count varies by query and a zero-shot query has
none. The projection and the embedding are what the neural variant of
\cref{sec:method:operator} consumes, the closed-form arms take the slots in
gene space, averaged uniformly for genetic transport and kernel-weighted for
chemical transport (\cref{sec:method:chemical}).

\textbf{Axis P} carries one slot holding the kernel-weighted mean response of
\emph{other} perturbations measured in the query context, $\sum_q
K(p,q)\,\delta(c, q)$, with $\log 1p$ of the total kernel mass as a confidence
scalar. For genetic perturbations $K$ is a STRING v12 edge weight between the
perturbed genes, restricted to the experimental and database channels at
confidence $\ge 0.7$ and truncated to the top $m = 32$ neighbours. We exclude
the text-mining and co-expression channels deliberately: both post-date and
partly derive from the Perturb-seq atlases these benchmarks are built on, so
including them would leak. Being a prior over gene relationships, this slot
needs no measurement of $p$ anywhere, which is what makes
unseen-perturbation prediction possible.

One term is specific to CRISPRi and is not part of either axis: the perturbed
gene's own predicted level is set to its control level times the median
knockdown ratio over the fitting perturbations. A knockdown's largest and most
certain effect is on its own transcript, and in the unseen-perturbation arm
that gene is otherwise absent from the evidence entirely. It is used there and
nowhere else.

There are two settings of $K$ that \cref{sec:tasks} distinguishes
(\cref{tab:subtasks}): transport is an identity kernel, so axis C is populated
and axis P redundant; unseen-perturbation prediction has no identity term, so
axis C is empty and axis P is the only signal; zero-shot context is the mirror
image, axis C populated and axis P non-existent.

\subsubsection{The context operator}
\label{sec:method:operator}

The operator of \cref{eq:operator} is fitted in closed form, per target
context, in two stages. Let $X$ be the matrix of analogue responses for the
training queries in that context and $Y$ the matrix of their measured
responses, both column-centred. We first fit a per-gene diagonal rescale $d$
by ridge regression with penalty $\mu = 0.1$, then a reduced-rank correction
on what the diagonal leaves behind:
\begin{align}
R &= Y_c - X_c \odot d \\
W^{\star} &= \left(X_c^{\!\top} X_c + \lambda I\right)^{-1} X_c^{\!\top} R,
\qquad \lambda = 10 \\
A &= \mathrm{diag}(d) + \Pi_r\!\left(W^{\star}\right), \qquad r = 128,
\end{align}
where $\Pi_r$ truncates to the leading $r$ right singular vectors of $X_c
W^{\star}$: rescale each gene's cross-context response, then correct the
residual inside a $128$-dimensional subspace. The operator has $0.518$M free
parameters at these settings and fits in six seconds on a CPU, with no
iterative training and no learning rate. Standing it up in a new context needs
that context's control cells and the conditions already measured in it. In the benchmark, it needs only 
$848$ perturbations on HepG2, one screen's worth and nothing else: no
pretraining corpus enters at any point.

Three settings of this same fit appear in the results, each chosen on
validation and listed once here. Genetic transport uses $\lambda = 10$,
$r = 128$, $\mu = 0.1$, the configuration the parameter count above refers to.
Chemical transport uses $\lambda = 0.1$ and $\mu = 0.1$ with \emph{no} rank
term. $W$ is left full and
its effective rank is bounded by the number of fitting conditions instead.
Unseen-perturbation prediction replaces the two stages with a single ridge at
$\lambda = 1$ in the rank-$128$ basis of the fitting responses, there being no
analogue to rescale gene-wise. In the chemical arms the ridge shrinks the
donor weights toward a prior $b_0$ rather than toward zero, with no fitting
condition in the target context the data term vanishes and the fit returns
$b_0$ exactly, which is the zero-shot case of \cref{eq:gmod} below and not a
separate model.

A \emph{neural} variant replaces the closed-form fit with a masked pool over
the slots of \cref{sec:method:slots}: a shared MLP encodes each slot from
$[W^{\!\top}\delta,\, e_{\mathrm{ctx}},\, e_{\mathrm{tgt}},\,
e_{\mathrm{type}},\, \mathrm{conf}]$, encoded slots are averaged under their
availability mask, and a head maps the pooled code plus a summary of what was
available back to the program basis. It exists because a single \emph{linear}
operator cannot switch behaviour on the availability mask, which costs accuracy
where evidence is richest (\cref{tab:subtasks}). Unless stated
otherwise, every mean-level number against an external benchmark comes from the
closed-form operator.

\subsubsection{The flow}
\label{sec:method:flow}

Per-cell shape is supplied by optimal-transport conditional flow matching in a
$64$-dimensional program latent. The velocity network is an MLP receiving
rank-$8$ hyper-LoRA updates generated from the perturbation encoding. The
latent samples are recentred before decoding, so that
\begin{equation}
\frac{1}{N}\sum_{n=1}^{N} z_n = 0
\quad\Longrightarrow\quad
\mathbb{E}\!\left[\hat{y}\right] = \mu
\label{eq:recentre}
\end{equation}
holds exactly. This is the identity that makes the decomposition auditable:
the flow cannot move any condition-mean metric, and its own contribution is readable from
distributional metrics.

\subsubsection{The decoder}
\label{sec:method:decoder}

The decoder turns $(\mu, z_n)$ and a basal cell into counts. The
multiplicative form \texttt{mm} applies a geometric shrinkage of the basal
profile ($g = 0.2$, which preserves exact zeros), multiplies by the per-cell
response, then rescales per condition and gene so the realised mean equals
$\mu$ exactly. That rescale prevents the
realised mean from drifting from the fitted one and maintains much of the model's measured
accuracy. $g$ was selected on validation so
the predicted number of significant genes is closest to the real count.

\subsubsection{Training with evidence dropout}
\label{sec:method:dropout}

A single checkpoint has to serve queries with different evidence available: a
query with three donor contexts and a prior, a query with a prior alone, a
query with neither. We train with \emph{evidence dropout}: each training row
independently drops axis-C slots, possibly all of them, and drops the
axis-P slot. A model trained with evidence always present never sees the
pattern it will be evaluated in. \cref{tab:dropout} shows this is not a
regularisation detail but the difference between a checkpoint that transfers
and one that survives only through very early stopping.

\subsubsection{The reliability head}
\label{sec:method:reliability}

A model that is to be used rather than benchmarked has to say which of its
answers to believe. We fit a small head predicting, for each
query and \emph{before any ground truth is seen}, the \pd{} that prediction
will achieve.

The head reads only quantities available at prediction time: how many
contexts measured $p$ and how much they agree, the norm of the pooled
analogue $x$, the norm of the prediction $\|\hat\mu - b\|$ and its
specificity against the context's own mean response, the donor cell counts,
a line-level transfer score, and the realised accuracy of the nearest fitted
perturbations in analogue space. It is trained by $5$-fold \emph{cross-fit}
over the perturbations the operator is fitted on: for each fold the operator
is refitted on the other folds and used to predict the held-out one, so every
training target is an out-of-fold realised accuracy and no test response is
touched. Predictions are mapped to the accuracy scale by isotonic regression
on out-of-line predictions. The head changes no prediction, it only orders
them.

One feature does most of the work: the norm of the predicted response alone
ranks queries at Spearman $0.836$ against the full head's $0.867$
(\cref{sec:res:reliability}). This is the saturated condition mean seen from the
other side: when retrieved evidence is weak the operator returns a small,
generic vector, and the size of what it returns is already most of the signal
about whether to trust it.

\subsection{One model, three genetic subtasks}
\label{sec:method:subtasks}

\Cref{tab:subtasks} states what changes between the three tasks
for the single trained checkpoint of \cref{tab:dropout}: there the
operator, the flow, the decoder and the training objective are byte-identical
across all three, and only the kernel and therefore which slots are populated
differ. The closed-form arms that produce the benchmark tables share that
structure and that kernel, and are fitted per task at the three settings of
\cref{sec:method:operator}.

\subsection{Chemical perturbations}
\label{sec:method:chemical}

For a compound measured in other cell lines the task is transport and the
kernel is again identity on the query perturbation, with donor contexts
weighted by $\mathrm{softmax}$ of their response correlation to the target
($T = 0.1$) computed on fitting conditions only. A condition is a drug--dose
pair, and dose enters through that identity alone, no parametric dose--response
is fitted. The operator keeps its form but is refitted at the
chemical settings of \cref{sec:method:operator} ($\lambda = 0.1$, per-gene term
$\mu = 0.1$, no rank term), and is fitted twice, once on the expression change
and once on the detection-rate change. Queries with no donor
line fall back to the in-context mean.

The decoder is the one component that changes. Chemical responses at this
depth are strongly zero-inflated, so \texttt{mm} is replaced by a
\emph{hurdle} decoder that uses the detection-rate operator to decide which
genes are observed at all and the expression operator to set their level.

\textbf{When the target context has no measured condition at all} there is
nothing to fit the operator on, and \cref{eq:operator} needs no special case:
the fitting term vanishes and $A$ collapses to the diagonal of its
zero-evidence prior,
\begin{equation}
A = \mathrm{diag}(r), \qquad
r_g = \left(\frac{\phi_{c,g} + \epsilon}{\bar{\phi}_g + \epsilon}\right)^{\!\gamma},
\qquad b = 0,
\label{eq:gmod}
\end{equation}
with $\phi_c$ the target's control-cell mean and $\bar\phi$ that mean averaged
over training contexts. Transport is \emph{multiplicative} in the control
profile: a gene barely expressed in the target cannot move as far as the donor
average says it should, and \cref{eq:gmod} restores that scaling gene-wise with
no context-specific parameter to fit. Only $\gamma$ and the floor $\epsilon$
are chosen, on six development lines inside the benchmark's own measured
difficulty band and never on the five held-out ones; $\gamma = 1$ is an
interior optimum and the result is robust to $\epsilon$ over two orders of
magnitude. Two falsification controls: substituting \emph{another} line's
control profile gives $-0.395$ \pd{} on $0$ of $6$ lines, and the cross-line
average profile gives exactly zero, so the gain is specific to the target
context rather than a reweighting by typical expression level.

\section{Results}
\label{sec:results}

\subsection{Protocol, and the gates every number passes}
\label{sec:res:protocol}

Four rules apply to every number below. \textbf{Selection on validation
only}: every architectural and hyper-parameter choice was made on validation
perturbations held out as both targets and donors. \textbf{Identical
ground truth}: competitors' released predictions are re-scored through our own
pipeline rather than quoted from their papers, and we require the scorer's
count of genes that are \emph{really} significant to match on both sides, a
gate that passes exactly on every line of \cref{sec:res:transport}. Where a
number is read from a published figure we say so and run no paired test.
\textbf{Paired tests with win rates}: differences are paired per perturbation
and bootstrapped $10{,}000$ times, reported as a mean difference, a $95\%$
interval and a win fraction, the last because a mean can hide a large minority
better served by the other model; where a table tallies many metrics at once
the tally is also given after Holm correction across that whole family, so a
win count is not inflated by simultaneous testing. 

\subsection{Cross-context transfer}
\label{sec:res:transport}

\textbf{The question.} Given a gene knockdown's measured effect in three cell
lines, predict its effect in a fourth. \textbf{The result.} With each of four
lines held out in turn and one recipe reused unchanged, \modelname{} wins
$86$ of $92$ paired metric comparisons against State \citep{adduri2026state},
loses two, and is inconclusive on four. State is the comparison throughout this
section and the next two, and is what ``the compared model'' means below.

\begin{table*}[t]
\caption{Cross-context transfer. Each cell line held out in turn; one recipe,
selected on HepG2 validation, reused unchanged. Cells are
\modelname{} / State \citep{adduri2026state}, in its released Replogle--Nadig
per-line configuration (\texttt{embed\_key: X\_hvg}, gene-space output). \textbf{W/L/I} counts wins, losses
and inconclusive results over the $23$ accuracy metrics cell-eval reports,
paired per perturbation with $10{,}000$ bootstrap resamples; Holm-corrected
across all $92$ the tally is $83$/$1$/$8$. State's released per-line predictions are
re-scored through our pipeline. Decoder: \texttt{mm}, $g = 0.2$. Task: transport (\cref{tab:tasks}).
$^{\dagger}$inconclusive.}
\label{tab:b3}
\vskip 0.1in
\begin{center}
\begin{footnotesize}
\begin{tabular}{lccccccc}
\toprule
held-out line ($n$) & W/L/I & \pd{} & DE Spearman & direction & Overlap@N & DE recall & MSE\,$\Delta$ $\downarrow$ \\
\midrule
HepG2 ($380$)  & \textbf{23/0/0} & \textbf{0.502}/0.371 & \textbf{0.710}/0.504 & \textbf{0.916}/0.774 & \textbf{0.248}/0.147 & \textbf{0.361}/0.213 & \textbf{0.0056}/0.0073 \\
K562 ($407$)   & \textbf{23/0/0} & \textbf{0.445}/0.320 & \textbf{0.715}/0.490 & \textbf{0.897}/0.748 & \textbf{0.243}/0.106 & \textbf{0.348}/0.159 & \textbf{0.0031}/0.0039 \\
RPE1 ($421$)   & 17/2/4          & \textbf{0.615}/0.482 & \textbf{0.722}/0.536 & \textbf{0.879}/0.770 & \textbf{0.286}/0.255 & 0.383/0.371$^{\dagger}$ & \textbf{0.0073}/0.0106 \\
Jurkat ($449$) & \textbf{23/0/0} & \textbf{0.451}/0.335 & \textbf{0.600}/0.371 & \textbf{0.888}/0.736 & \textbf{0.239}/0.118 & \textbf{0.324}/0.159 & \textbf{0.0051}/0.0066 \\
\bottomrule
\end{tabular}
\end{footnotesize}
\end{center}
\vskip -0.1in
\end{table*}

\Cref{tab:b3} gives the headline metrics and \cref{fig:forest} the full
panel. The recipe: operator $A$, the flow, and the \texttt{mm} decoder at
$g = 0.2$, was selected on HepG2 validation and then applied to K562, RPE1
and Jurkat with no per-line tuning of any kind.

This is transport, not unseen-perturbation prediction: the
operator reads the test perturbation's response in the three donor lines ---
data the compared model also had, but easier than the name may suggest to a
reader coming from the GEARS literature.

\textbf{Line-specific, not a cross-line average.}
\label{sec:res:linespecific}%
On perturbations measured in all four lines, above median effect size, and in
the bottom quartile by cross-line top-$100$ overlap ($n = 15$ --- the least
consistent responses), mean recovery of the held-out line's top-$100$ genes
for \modelname{}, the compared model and a transfer-from-the-other-three
baseline is $0.57/0.44/0.37$ (HepG2), $0.48/0.39/0.29$ (K562),
$0.75/0.70/0.33$ (RPE1) and $0.52/0.41/0.29$ (Jurkat). Both models see the
held-out line's controls and some of its other perturbations.

\textbf{Complex structure survives transfer.} Knocking down two members of one
protein complex should give similar responses, and it does: complex-mate
precision@$5$ puts us inside the real data's confidence interval on all four
lines and ahead of the compared model by $0.10$--$0.13$ on every one
(\cref{fig:complex}).

\subsection{Chemical perturbations transport too}
\label{sec:res:chem}

\textbf{The question.} Does the same operator work on drug response rather
than gene knockdown? \textbf{The result.} On Tahoe-100M, with the recipe of
\cref{sec:method:chemical} and one declared test look over all five held-out
lines, we lead both of State's released arms on every line scored so far:
$32$ of $42$ line--metric comparisons against its stronger few-shot arm, $35$
of $42$ against the other.

\begin{table}[t]
\caption{Chemical transport: Tahoe-100M, State's own few-shot split, $733$
held-out drug--dose conditions per line.  HepG2/C3A is \emph{paired} per condition
against State's own per-condition values with a $95\%$ bootstrap interval
($17$ of $26$ metrics favour us, $5$ favour State, $4$ inconclusive); C32 and
Hs~766T are compared against State's published per-line means, which on
HepG2/C3A agree with our re-scoring of its predictions to within $0.002$ on
every metric. \emph{gene} is State's \texttt{X\_hvg} arm, its \emph{stronger}
few-shot one by Arc's own report; \emph{embed} is \texttt{X\_state}. DE recall is the one metric we lose on all three lines and is shown
beside the four we win. Task: transport (\cref{tab:tasks}). Decoder: hurdle.}
\label{tab:chem}
\vskip 0.1in
\begin{center}
\begin{footnotesize}
\begin{tabular}{@{}l@{\ }l@{\ }r@{\ }r@{\ }r@{\ }r@{\ }r@{}}
\toprule
line & model & \pd{} & Ov@N & Ov@50 & PRAUC & DErec \\
\midrule
\multirow{3}{*}{HepG2}
 & \modelname{}  & \textbf{0.925} & \textbf{0.585} & \textbf{0.237} & \textbf{0.733} & 0.593 \\
 & State, gene   & 0.909 & 0.477 & 0.114 & 0.600 & \textbf{0.637} \\
 & State, embed  & 0.900 & 0.466 & 0.082 & 0.568 & 0.636 \\
\midrule
\multirow{3}{*}{C32}
 & \modelname{}  & \textbf{0.928} & \textbf{0.662} & \textbf{0.207} & \textbf{0.807} & 0.665 \\
 & State, gene   & 0.920 & 0.530 & 0.106 & 0.703 & \textbf{0.730} \\
 & State, embed  & 0.902 & 0.547 & 0.080 & 0.670 & 0.692 \\
\midrule
\multirow{3}{*}{Hs766T}
 & \modelname{}  & \textbf{0.922} & \textbf{0.586} & \textbf{0.185} & \textbf{0.740} & 0.592 \\
 & State, gene   & 0.913 & 0.505 & 0.109 & 0.646 & \textbf{0.676} \\
 & State, embed  & 0.906 & 0.470 & 0.077 & 0.591 & 0.664 \\
\bottomrule
\end{tabular}
\end{footnotesize}
\end{center}
\vskip -0.1in
\end{table}

The margins are larger than on the genetic side and they repeat on every line:
\pd{} $+0.008$ to $+0.016$, Overlap@N $+0.081$ to $+0.132$, Overlap@$50$ about
twice State's value, PR-AUC $+0.094$ to $+0.134$, and precision@N, direction
match, ROC-AUC and MAE all ours on all three. The losses are the same shape as
on the genetic side: we under-call differential expression --- DE recall
$-0.045$ to $-0.084$ on every line --- while scoring its direction and the top
of its list better, and the small remainder is split (discrimination $L_2$ and
LFC Spearman each lose on two lines of three). An ablation locates both: with
\texttt{mm} in place of the hurdle decoder, \pd{} is unchanged at $0.925$ but
Overlap@N falls to $0.412$, below State --- the mean-level win is the
operator's, the differential-expression win is the decoder's.

\subsection{Zero-shot context}
\label{sec:res:zeroshot}

\textbf{The question.} Predict responses in a context whose perturbations have
never been measured, from its control cells alone. \textbf{The result.} On
State's own Tahoe zero-shot split, all five held-out lines, we lead its
\emph{stronger} zero-shot arm by $0.159$ \pd{} on every line, with a
predictor that has no context-specific parameter to fit.

\begin{table}[t]
\caption{Zero-shot context, chemical perturbations: State's own Tahoe
zero-shot split, all five held-out lines, $5{,}682$ drug--dose conditions,
\pd{}, paired per condition against State's per-condition values with
$10{,}000$ resamples. \emph{embed} is State's \texttt{X\_state} arm, its
\emph{stronger} zero-shot one; \emph{gene} is \texttt{X\_hvg}; both are scored
against identical ground truth. Our two arms differ only in what they may know
about the held-out line: \emph{ctrl} uses nothing but its DMSO control-cell
mean, \emph{plate} also uses which plate each condition was run on. Every
cell of both our rows beats both State arms, and every interval excludes zero.}
\label{tab:zschem}
\vskip 0.1in
\begin{center}
\begin{footnotesize}
\begin{tabular}{@{}l@{\ }r@{\ }r@{\ }r@{\ }r@{\ }r@{\ \ }r@{}}
\toprule
 & C32 & HOP62 & HepG2 & Hs766T & PANC-1 & pooled \\
\midrule
State, gene     & 0.470 & 0.462 & 0.313 & 0.339 & 0.328 & 0.382 \\
State, embed    & 0.616 & 0.737 & 0.406 & 0.609 & 0.615 & 0.597 \\
\midrule
\modelname{}, ctrl   & 0.653 & 0.808 & 0.519 & 0.694 & 0.739 & 0.683 \\
\modelname{}, plate  & \textbf{0.690} & \textbf{0.831} & \textbf{0.737} & \textbf{0.763} & \textbf{0.757} & \textbf{0.756} \\
\bottomrule
\end{tabular}
\end{footnotesize}
\end{center}
\vskip -0.1in
\end{table}

In \Cref{tab:zschem}, with empty the
evidence slots, the operator of \cref{eq:operator} has nothing to fit, so it
collapses to the diagonal of \cref{eq:gmod}: the panel's average response to
that drug, rescaled gene-wise by the ratio of the target's control profile to
the training average. There is no context-specific weight in it, $\gamma$ and
$\epsilon$ were fixed on six development lines, and nothing was selected on
these five. Pooled \pd{} is $0.756$ against State's $0.597$ ---
$+0.159$ $[+0.155, +0.164]$, win rate $0.874$, five lines of five --- in the
same $2{,}000$-gene space against identical ground truth, and $+0.374$ against
its gene-space arm. The conservative arm, which knows nothing about the line
but its control cells, reaches $0.683$: $+0.086$ $[+0.083, +0.089]$, win rate
$0.825$, again five of five. The largest margin is on HepG2/C3A, the most
transcriptionally distinct line in the panel and the one State finds hardest
($+0.331$), which is what a multiplicative transport law predicts and an
additive one does not.

\textbf{What the headline arm is allowed to know.} Its extra input is the plate
identity of each held-out condition, which converts the target's own control
cells into a plate-matched reference. Three audits bound it. State is given a
batch covariate in the same split with $1{,}344$ levels --- exactly
$14 \times 96$, plate by well, where the whole panel holds only $700$
line--plate pairs --- so this arm uses strictly less experimental metadata than
State does. Restricting to the $4{,}917$ conditions that sit on a single plate,
where no count from the scored condition can enter, gives $+0.161$ rather than
$+0.159$. And randomising all ${\sim}1{,}137$ perturbed rows of the target line
leaves every prediction bit-identical: no response measured in the held-out
line reaches the model, whose donor pool is the $45$ training lines only. The
control-only arm needs none of this and still wins five of five. On Replogle
this regime stays validation-only.

\subsection{Unseen perturbations}
\label{sec:res:unseen}

\textbf{The question.} Predict the response to a gene knockdown that has been
measured in no cell line at all. \textbf{The result.} On the Systema
benchmark \modelname{} improves on the best published value in $14$ of the
$16$ benchmark columns, and leads by a factor of two to five on the one
metric that cannot be gamed by a constant vector.

\begin{table}[t]
\caption{Unseen single-gene perturbations, Systema benchmark, mean over three
seeds. Competitor numbers are read from the published figures; for Adamson and Norman only the best
published value per column is shown, and the method achieving it differs by
column. Task: unseen perturbation
(\cref{tab:tasks}).}
\label{tab:systema}
\vskip 0.1in
\begin{center}
\begin{footnotesize}
\begin{tabular}{@{}l@{\ \ }r@{\ \ }r@{\ \ }r@{\ \ }r@{}}
\toprule
 & \pd{} & $\Delta_{20}$ & \pd{}$_{\text{pert}}$ & cent. \\
\midrule
\multicolumn{5}{@{}l}{\emph{Replogle RPE1}} \\
GEARS            & 0.48 & 0.55 & 0.19 & 0.59 \\
scGPT            & 0.52 & 0.66 & 0.08 & 0.52 \\
Perturbed mean   & 0.55 & 0.62 & 0.08 & 0.50 \\
\modelname{}     & \textbf{0.599} & \textbf{0.752} & \textbf{0.391} & \textbf{0.696} \\
\midrule
\multicolumn{5}{@{}l}{\emph{Replogle K562} (genome-wide)} \\
GEARS            & 0.22 & 0.31 & 0.00 & 0.50 \\
scGPT            & 0.29 & 0.46 & 0.03 & 0.53 \\
Perturbed mean   & 0.32 & 0.41 & 0.06 & 0.49 \\
\modelname{}     & \textbf{0.423} & \textbf{0.615} & \textbf{0.309} & \textbf{0.684} \\
\midrule
\multicolumn{5}{@{}l}{\emph{Adamson}} \\
Best published   & 0.70 & 0.79 & 0.16 & 0.60 \\
\modelname{}     & \textbf{0.734} & \textbf{0.810} & \textbf{0.330} & 0.598 \\
\midrule
\multicolumn{5}{@{}l}{\emph{Norman} (CRISPRa)} \\
Best published   & 0.49 & \textbf{0.59} & 0.16 & 0.63 \\
\modelname{}     & \textbf{0.517} & 0.579 & \textbf{0.265} & \textbf{0.673} \\
\bottomrule
\end{tabular}
\end{footnotesize}
\end{center}
\vskip -0.1in
\end{table}

\Cref{tab:systema} reports four datasets. The column to read is
\pd{} (pert), the perturbation-referenced correlation, which removes the
predict-the-mean degeneracy that inflates the plain \pd{} column: on Replogle
RPE1 we reach $0.391$ against $0.19$ for the best published method, and on
K562 $0.309$ against $0.06$.

\subsection{Breadth without per-dataset tuning}
\label{sec:res:breadth}

\textbf{The question.} Does the same mean head work on datasets it was not
designed around, without touching it? \textbf{The result.} On seven genetic
datasets from scPerturBench, with the mean head frozen and no per-dataset
tuning, it wins correlation, MSE and Wasserstein distance almost everywhere
and loses energy distance and symmetric KL to a train-mean baseline. This is a breadth
check, not a leadership claim: we did not re-run the published methods, so we compare against our own baselines
(\cref{tab:scpb}). The pattern is consistent --- the two metrics
we lose are whole-distribution divergences that a constant predictor at the
centre of the training data scores well on, and the three we win are those
sensitive to a specific perturbation's direction.

\subsection{Knowing which predictions to trust}
\label{sec:res:reliability}

\textbf{The question.} Before seeing any truth, can the model say which of
its own predictions will be wrong? \textbf{The result.} Yes, and well enough
to matter: ranking the four held-out lines' test queries by predicted
reliability and answering only the top half raises mean \pd{} from $0.503$ to
$0.732$ and cuts the share of failed queries (\pd{} $< 0.2$) from $22.3\%$
to $2.3\%$.

\textbf{How to use it.} The head gives every query a predicted \pd{} before
any experiment is run. A user sorts queries by that score and keeps the top
$X\%$; the more they drop, the more accurate what remains. Keeping
everything gives mean \pd{} $0.503$ with $22.3\%$ of queries failed;
keeping the top $90\%$ gives $0.549$ and $15.9\%$; the top $75\%$, $0.618$
and $8.6\%$; the top half, $0.732$ and $2.3\%$; and the top quarter, $0.845$
and $0.2\%$ (means over the four held-out lines). The head only orders
predictions and never changes one, so every other result in this paper is
scored on all queries.

\Cref{tab:reliability} and \cref{fig:reliability} report the head of
\cref{sec:method:reliability} on the same four-line test split as
\cref{sec:res:transport}. Three readings matter.

\textbf{Selective prediction works.} The accuracy--coverage curve of
\cref{fig:reliability}a sits close to the oracle that orders queries by their
true accuracy: per line, the head closes $86$--$91\%$ of the gap between
random ordering and that oracle. For a user choosing which predicted
targets to take into an experiment, this is the number that governs cost,
not the mean over all queries.

\textbf{The ordering is mostly one number.} The norm of the predicted
response alone reaches Spearman $\rho = 0.836$ with realised \pd{} and AUROC
$0.885$, against the fitted head's $0.867$ and $0.899$; at half coverage it
reaches mean \pd{} $0.721$ against the head's $0.732$. Reliability in this
architecture is predictable and cheap, which is a stronger claim than needing
a learned confidence model.

\textbf{Where the compared model wins, the head has already said so.}
Binning test queries by predicted reliability, our win rate against the
compared model rises monotonically from $69\%$ in the least reliable quartile
to $92\%$ in the most (\cref{fig:reliability}c). We lead on average in every
quartile, so the head is not merely separating our wins from our losses, but
the queries where the gap closes are flagged in advance.

Three caveats. This is a \emph{second} declared look at this test set: the
first used a head trained without donor-free queries, extrapolated badly on
the $8$--$17$ such queries per line and lost to the norm alone on all four
lines; both runs are in the released logs. Calibration error averages $0.051$
and is asymmetric --- the lowest bin predicts $0.20$ and realises $0.11$ ---
so an operating threshold should sit above the accuracy a user will accept.
And ranking does not transfer to the chemical split. Re-fitted on Tahoe under
the same recipe and declared the same way, a first head failed outright on
HepG2/C3A (Spearman $0.146$, calibration error $0.606$) because its
cross-fit saw more donors per query than the test split allows; the
corrected head fixes calibration (error $0.025$) but still ranks at only
$\rho = 0.154$. Our win rate against the compared model still rises across
its quartiles, from $78\%$ to $90\%$. A likely reason, not yet tested, is that
Tahoe \pd{} sits near ceiling ($0.925$), leaving little spread to rank. On
Tahoe the head is so far a calibration result, not a ranking result.

\section*{Code and data availability}

All code: kernels, operator, flow, decoders, reliability head and
evaluation harness will be released publicly under a permissive licence
allowing commercial use, including by biotechnology and pharmaceutical
companies, with the configuration files and seeds needed to reproduce every
number here. 

\section*{Impact statement}

This work predicts transcriptional responses to perturbations, with the
intended benefit of reducing the wet-lab experiments needed to prioritise
targets and compounds.  We release the reliability head of
\cref{sec:res:reliability} alongside the model and recommend gating on it.
Training uses only public cell-line screens and predicts population-level
expression, not clinical outcomes; the model is not suitable for clinical
decision-making and we make no such claim.

\bibliography{references}
\bibliographystyle{icml2026}

\appendix

\section{Models in the field}
\label{app:landscape}

Every published model we are aware of that predicts single-cell perturbation
responses, with what was publicly available on 2026-11-30 and under which
licence.

\begin{table*}[t]
\caption{The landscape this work sits in. ``Release'' is what was publicly
available on 2026-11-30; $\dagger$ marks a non-commercial licence.
$\Delta$ = predicts a mean shift, $\mathcal{D}$ = predicts a distribution,
``both'' = predicts each with a separate component. ``Pretraining'' counts
cells seen before the benchmark's own training split; ``none'' means the model
is fitted per dataset.}
\label{tab:landscape}
\vskip 0.1in
\begin{center}
\begin{footnotesize}
\begin{tabular}{llllll}
\toprule
Model & Year & Pretraining & Perturbations & Pred. & Release \\
\midrule
\multicolumn{6}{l}{\emph{Observational foundation models}} \\
Geneformer \citep{theodoris2023geneformer}          & 2023 & 30M cells  & genetic           & $\Delta$      & code, weights \\
scGPT \citep{cui2024scgpt}                          & 2024 & 33M cells  & genetic           & $\Delta$      & code, weights \\
scFoundation \citep{hao2024scfoundation}            & 2024 & 50M cells  & genetic, chem.    & $\Delta$      & code, weights \\
scPRINT \citep{kalfon2025scprint}                   & 2025 & 50M cells  & networks          & ---           & code, weights \\
Nicheformer \citep{tejada2025nicheformer}           & 2025 & 110M cells & spatial           & ---           & code, weights \\
TranscriptFormer \citep{pearce2026transcriptformer} & 2026 & 112M cells & ---               & ---           & code, weights \\
C2S-Scale \citep{rizvi2026c2sscale}                 & 2026 & 1B tokens  & genetic, chem.    & $\Delta$      & code, weights \\
Tahoe-x1 \citep{tahoe2025x1}                        & 2025 & 266M cells & chemical          & $\Delta$      & code, weights \\
\midrule
\multicolumn{6}{l}{\emph{Perturbation-specific models}} \\
scGen \citep{lotfollahi2019scgen}                   & 2019 & none       & genetic, stimulus & $\Delta$      & code \\
CPA \citep{lotfollahi2023cpa}                       & 2023 & none       & chem., dose       & $\Delta$      & code \\
GEARS \citep{roohani2024gears}                      & 2024 & none       & genetic, combo.   & $\Delta$      & code \\
CellOT \citep{bunne2023cellot}                      & 2023 & none       & chem., stimulus   & $\mathcal{D}$ & code \\
biolord \citep{piran2024biolord}                    & 2024 & none       & chem., genetic    & $\Delta$      & code \\
CellFlow \citep{klein2025cellflow}                  & 2025 & none       & chem., genetic    & $\mathcal{D}$ & code \\
SLIM \citep{hu2026slim}                             & 2026 & none       & genetic           & $\Delta$      & code \\
\midrule
\multicolumn{6}{l}{\emph{Context-conditional models at scale}} \\
State \citep{adduri2026state}                       & 2026 & 167M cells & gen., chem., cyto.& $\mathcal{D}$ & code, weights$^\dagger$ \\
Stack \citep{stack2026}                             & 2026 & 149M cells & gen., chem., donor& $\mathcal{D}$ & code, weights$^\dagger$ \\
X-Cell \citep{xcell2026}                            & 2026 & 25.6M pert.& genetic, pathway  & $\mathcal{D}$ & none \\
\midrule
\modelname{} (this work)                            & 2026 & none       & genetic           & both          & code, weights \\
\bottomrule
\end{tabular}
\end{footnotesize}
\end{center}
\vskip -0.1in
\end{table*}

\section{Qualitative results}
\label{app:qual}

Selection rules for every example shown were fixed before any model output
was examined and are recorded with the figure scripts.

\subsection{Single-cell distributions}
\label{app:qual:cells}

\begin{figure*}[p]
\centering
\includegraphics[width=\textwidth]{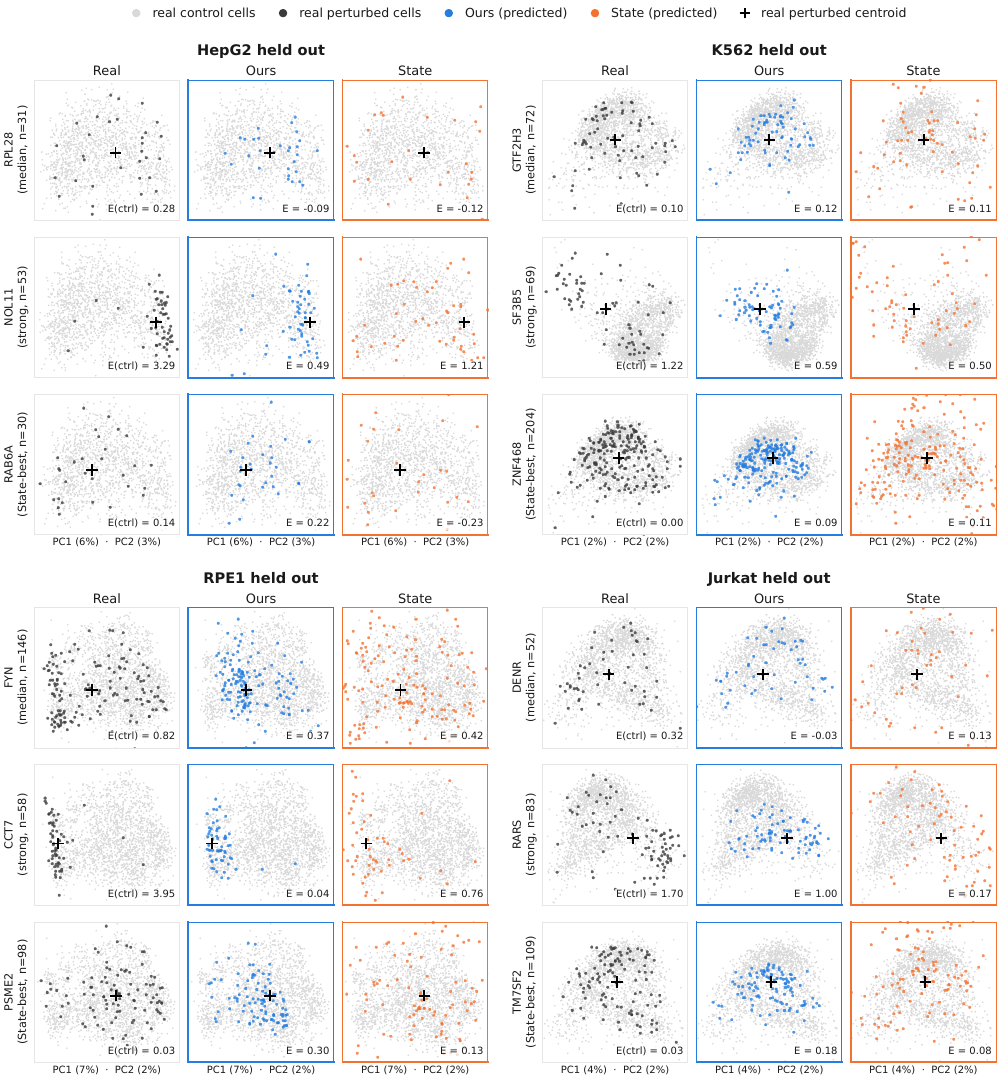}
\caption{Predicted single-cell populations against real ones. For each of
twelve example perturbations (three per held-out line), a two-component PCA
is fitted on the real control cells plus the real perturbed cells, and the
real, \modelname{} and compared-model perturbed cells are projected into that
basis over the real-control background. The black cross marks the real
perturbed centroid. $E$ is the unbiased energy distance to the real perturbed
cells computed in the full $2{,}000$-gene space, so it can sit slightly below
zero at the noise floor; on the real panel $E(\mathrm{ctrl})$ is the score a
``no change'' prediction would get. The three examples per line are the
median perturbation by our own accuracy, the perturbation at the $95$th
percentile of real effect size, and the perturbation on which the compared
model beats us by the largest margin --- rules fixed before any model output
was examined. On strong perturbations \modelname{} places the predicted cloud
on the real one: $E = 0.49$ against $1.21$ on HepG2 NOL11, $0.04$ against
$0.76$ on RPE1 CCT7. Two effects no condition-mean metric can see: our clouds
are consistently \emph{tighter} than the real cells and the compared model's
consistently \emph{wider}, and on weak perturbations neither beats a
prediction of ``no change''.}
\label{fig:cellspca}
\end{figure*}

\subsection{Per-perturbation examples}
\label{app:qual:examples}

\begin{figure*}[p]
\centering
\includegraphics[width=\textwidth]{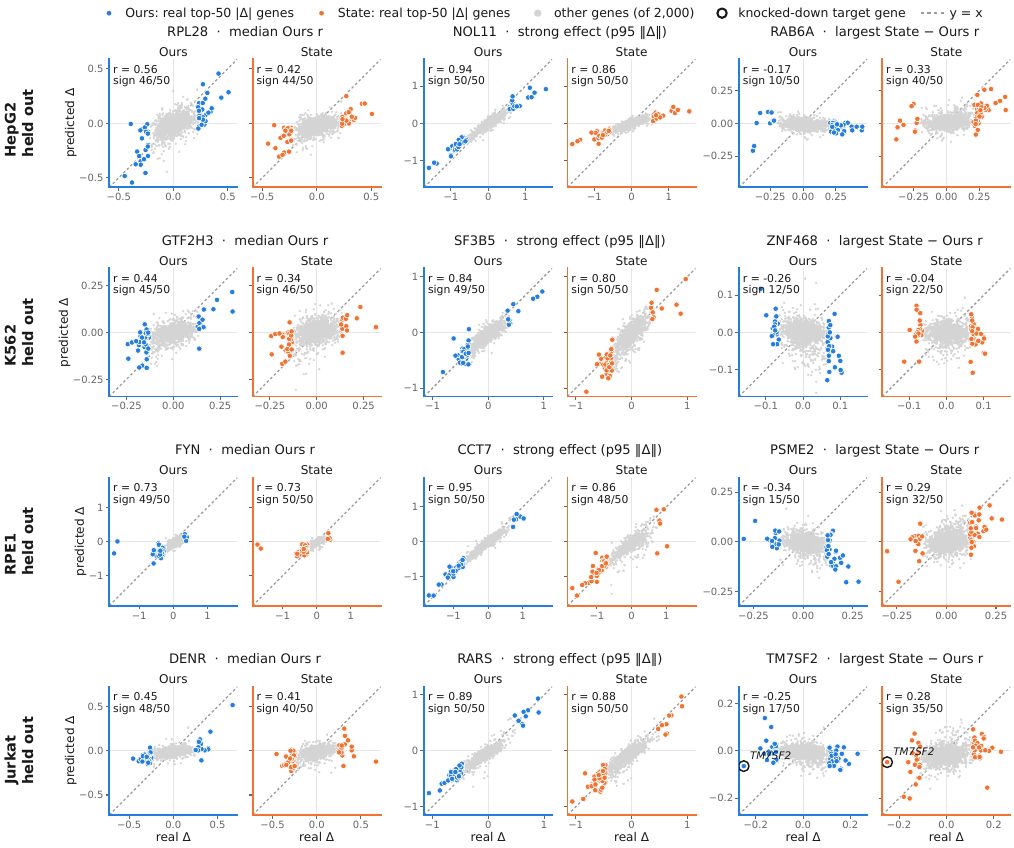}
\caption{Predicted against real per-gene response $\Delta$ over
$2{,}000$ genes, for twelve example perturbations, \modelname{} and the
compared model side by side with shared axis limits so that magnitude is
directly comparable. The real top-$50$ genes by $|\Delta|$ are highlighted;
$y = x$ is dashed; Pearson $r$ and top-$50$ sign agreement are printed in
each panel. Columns are median, strong and compared-model-best as defined in
\cref{fig:cellspca}. The third column is selected to be our largest deficit:
on those four perturbations, all at or below their line's median effect size,
we predict a structured response pointing the \emph{wrong way}, $r$ between
$-0.17$ and $-0.34$ with $10$--$17$ of $50$ genes signed correctly, while the
compared model sits nearer null.}
\label{fig:deltaex}
\end{figure*}

\subsection{Biological structure in the predictions}
\label{app:qual:structure}

\begin{figure*}[p]
\centering
\includegraphics[width=\textwidth]{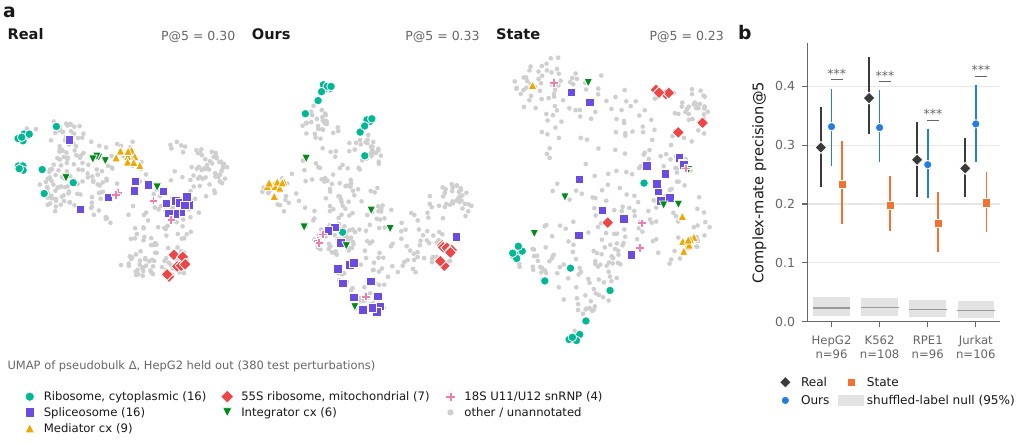}
\caption{Protein-complex structure in predicted responses. (a) UMAP of the
per-perturbation response vectors for the real data, \modelname{} and the
compared model, with members of six CORUM complexes coloured and
shape-coded; the embedding is fitted separately per panel on that panel's own
$380 \times 2{,}000$ response matrix, so positions are comparable within a
panel and not across panels. (b) Complex-mate precision@$5$ by line against a
shuffled-label null, with $95\%$ bootstrap intervals over queries. Over CORUM
complexes with at least three members among the test perturbations,
precision@$5$ for real data / \modelname{} / compared model / shuffled null is
$0.30/0.33/0.23/0.024$ (HepG2), $0.38/0.33/0.20/0.024$ (K562),
$0.28/0.27/0.17/0.021$ (RPE1) and $0.26/0.34/0.20/0.020$ (Jurkat) --- within
the real data's interval on all four lines, roughly $14\times$ the null, and
ahead of the compared model by $0.10$--$0.13$ on each (Wilcoxon
$p \le 5 \times 10^{-4}$). Precision@$5$ rewards coherence rather than
accuracy, so this bounds at ``biologically organised'' rather than ``correct''}
\label{fig:complex}
\end{figure*}

\subsection{Line-specific responses}
\label{app:qual:linespec}

\begin{figure}[t]
\centering
\includegraphics[width=\columnwidth]{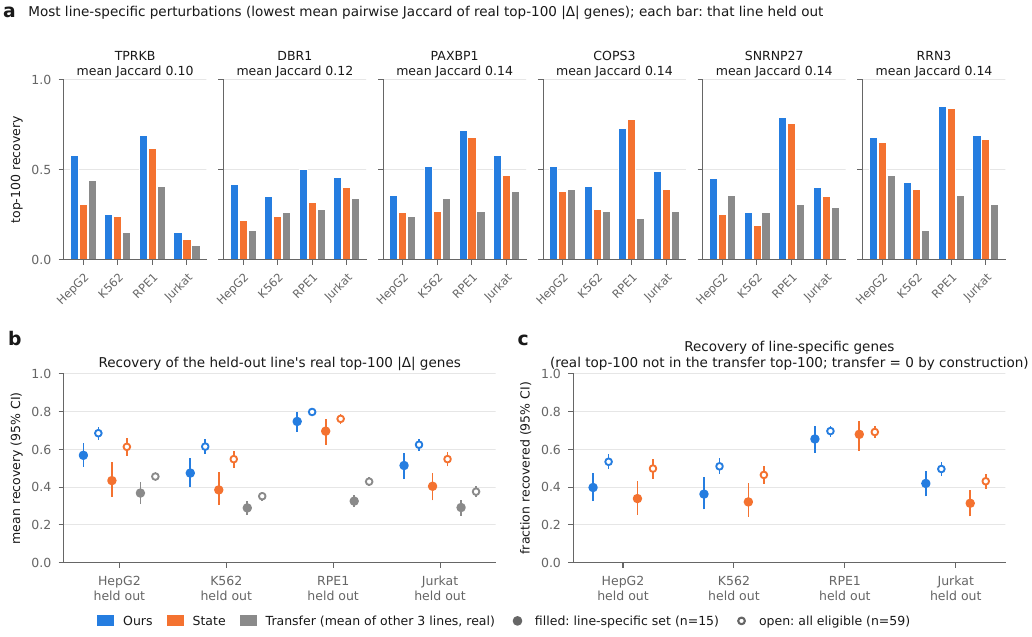}
\caption{Recovery of a held-out cell line's top-$100$ response genes on the
$15$ perturbations whose response is least consistent across lines, against a
baseline that transfers the mean response of the other three lines. The
selection is independent of both models.}
\label{fig:linespec}
\end{figure}

\subsection{Where the accuracy comes from}
\label{app:qual:mechanism}

\begin{table}[t]
\caption{Reliability of the reliability head, Replogle four-line transport,
test split, $1{,}657$ queries. $\rho$ is Spearman between predicted and
realised \pd{}; AUROC is for the event \pd{} $< 0.2$, a threshold fixed
before the head was fitted. ``Top $\frac{1}{2}$'' answers only the half of
queries with the highest predicted reliability. The head is fitted by
cross-fit on the operator's own fitting set and sees no test response.}
\label{tab:reliability}
\vskip 0.1in
\begin{center}
\begin{footnotesize}
\begin{tabular}{@{}l@{\ \ }r@{\ \ }r@{\ \ }r@{\ \ }r@{\ \ }r@{\ \ }r@{}}
\toprule
 & & & \multicolumn{2}{c}{\pd{} $\uparrow$} & \multicolumn{2}{c}{failed $\downarrow$} \\
\cmidrule(lr){4-5}\cmidrule(lr){6-7}
line & $\rho$ & AUROC & all & top $\frac{1}{2}$ & all & top $\frac{1}{2}$ \\
\midrule
K562   & 0.878 & 0.931 & 0.445 & \textbf{0.671} & 27.8\% & \textbf{2.5\%} \\
RPE1   & 0.840 & 0.851 & 0.615 & \textbf{0.829} & 13.8\% & \textbf{1.4\%} \\
Jurkat & 0.870 & 0.898 & 0.451 & \textbf{0.663} & 21.6\% & \textbf{2.7\%} \\
HepG2  & 0.886 & 0.916 & 0.502 & \textbf{0.765} & 26.1\% & \textbf{2.6\%} \\
\midrule
mean   & 0.867 & 0.899 & 0.503 & \textbf{0.732} & 22.3\% & \textbf{2.3\%} \\
$\|\hat\mu\|$ alone & 0.836 & 0.885 & 0.503 & 0.721 & 22.3\% & --- \\
\bottomrule
\end{tabular}
\end{footnotesize}
\end{center}
\vskip -0.1in
\end{table}

\begin{figure*}[t]
\centering
\includegraphics[width=\textwidth]{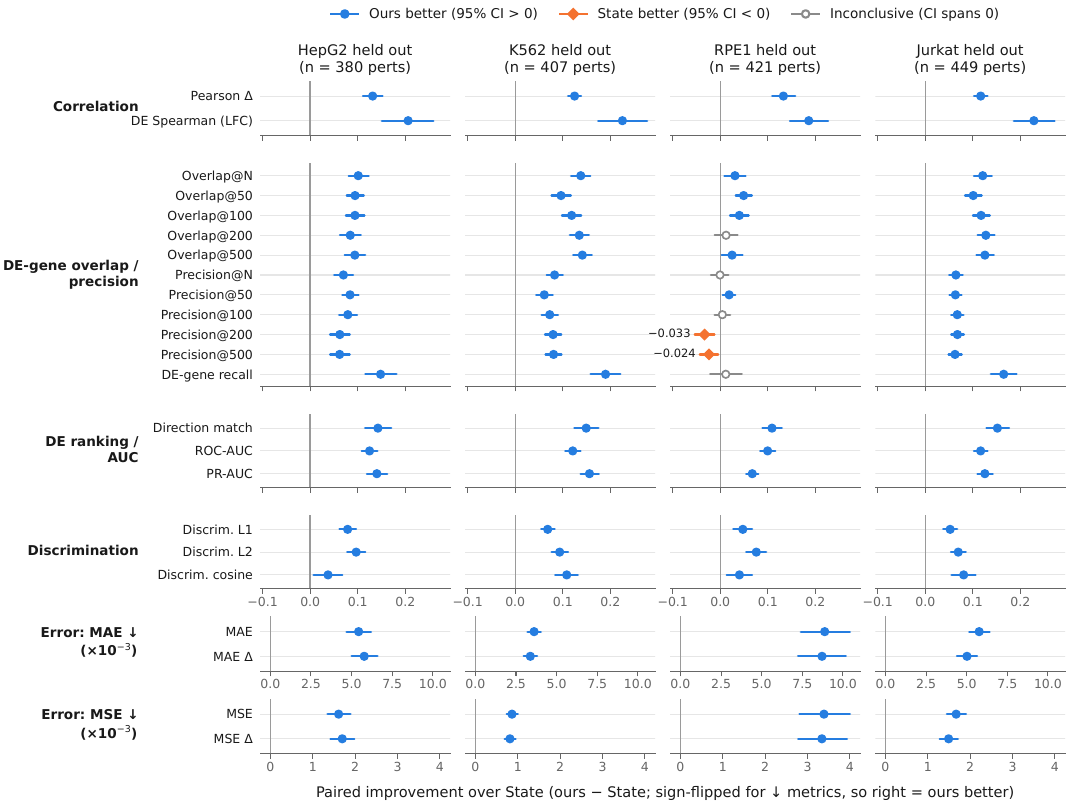}
\caption{Paired improvement over the compared model on $23$ cell-eval metrics,
for each of four held-out cell lines, with $95\%$ bootstrap confidence
intervals ($10{,}000$ resamples, paired per perturbation). Positive is better
for \modelname{}; the sign is flipped for the two error metrics so that right
is always better. $86$ of $92$ cells favour \modelname{} significantly; the
two orange diamonds are the two significant losses, both precision at large
$k$ on RPE1.}
\label{fig:forest}
\end{figure*}

\begin{table}[t]
\caption{Everything that differs between the three genetic subtasks, where the operator, flow
and decoder are identical in all three. The closed-form arms behind the
benchmark tables share this structure and refit the operator per task
(\cref{sec:method:operator}).}
\label{tab:subtasks}
\vskip 0.1in
\begin{center}
\begin{small}
\begin{tabular}{lccc}
\toprule
 & transport & unseen $p$ & zero-shot $c$ \\
\midrule
kernel $K$       & identity & STRING   & identity \\
axis C slots     & $1$--$3$ & none     & $1$--$n$ \\
axis P slot      & redundant & the signal & impossible \\
$\phic$ source   & fitted   & fitted   & controls \\
\bottomrule
\end{tabular}
\end{small}
\end{center}
\vskip -0.1in
\end{table}

\begin{table*}[t]
\caption{Breadth without per-dataset tuning: seven genetic datasets from
scPerturBench, unseen single perturbations, three seeds, top-$100$ DE genes,
test split. The mean head is frozen from \cref{sec:res:transport} and nothing
is tuned per dataset. \textbf{Bold} marks the better of the two arms. A
control-mean baseline is worse than both on every metric of every dataset and
is omitted; its correlation never exceeds $0.072$. Decoder: \texttt{mm},
$g = 0.2$.}
\label{tab:scpb}
\vskip 0.1in
\begin{center}
\begin{footnotesize}
\begin{tabular}{llccccc}
\toprule
dataset & arm & PCC\,$\Delta$ $\uparrow$ & MSE $\downarrow$ & E-dist $\downarrow$ & symKL $\downarrow$ & Wass. $\downarrow$ \\
\midrule
\multirow{2}{*}{Adamson}
 & \modelname{} & \textbf{0.696} & \textbf{0.038} & 0.809 & 26.56 & \textbf{28.3} \\
 & train mean   & 0.573 & 0.050 & \textbf{0.756} & \textbf{25.95} & 36.9 \\
\midrule
\multirow{2}{*}{Frangieh}
 & \modelname{} & \textbf{0.589} & \textbf{0.0074} & \textbf{0.162} & 41.61 & \textbf{32.8} \\
 & train mean   & 0.363 & 0.0098 & 0.212 & \textbf{41.32} & 34.7 \\
\midrule
\multirow{2}{*}{Papalexi}
 & \modelname{} & \textbf{0.539} & \textbf{0.060} & 0.842 & 36.44 & \textbf{29.2} \\
 & train mean   & 0.219 & 0.063 & \textbf{0.805} & \textbf{36.40} & 35.8 \\
\midrule
\multirow{2}{*}{Replogle\_exp7}
 & \modelname{} & \textbf{0.562} & \textbf{0.214} & 3.84 & 34.99 & \textbf{66.1} \\
 & train mean   & 0.537 & 0.222 & \textbf{2.73} & \textbf{32.80} & 105.4 \\
\midrule
\multirow{2}{*}{Replogle\_exp8}
 & \modelname{} & 0.514 & 0.148 & 2.28 & 40.59 & \textbf{50.9} \\
 & train mean   & \textbf{0.542} & \textbf{0.137} & \textbf{1.84} & \textbf{39.72} & 77.1 \\
\midrule
\multirow{2}{*}{TianActivation}
 & \modelname{} & \textbf{0.707} & \textbf{0.0117} & 0.246 & 43.17 & \textbf{22.2} \\
 & train mean   & 0.586 & 0.0118 & \textbf{0.219} & \textbf{40.58} & 25.2 \\
\midrule
\multirow{2}{*}{TianInhibition}
 & \modelname{} & \textbf{0.778} & \textbf{0.0029} & \textbf{0.107} & \textbf{42.80} & \textbf{10.9} \\
 & train mean   & 0.525 & 0.0037 & 0.129 & 43.14 & 13.3 \\
\bottomrule
\end{tabular}
\end{footnotesize}
\end{center}
\vskip -0.1in
\end{table*}

\begin{table}[t]
\caption{One checkpoint against per-pattern specialists, \pd{} on validation,
mean over three seeds (seed spread $\pm 0.0003$, so differences above $0.001$
are real). Rows are the training arm, columns the evidence pattern seen at
evaluation. All four arms are the same architecture in the same vehicle and
differ only in what training made available; these numbers are not comparable
to the closed-form operator of \cref{sec:res:transport}, which is better
tuned.}
\label{tab:dropout}
\vskip 0.1in
\begin{center}
\begin{small}
\begin{tabular}{lcccc}
\toprule
training arm & C only & P only & C$+$P & none \\
\midrule
C specialist   & \textbf{0.5113} & 0.4443 & 0.5097 & 0.4102 \\
P specialist   & 0.4148 & 0.4614 & 0.4429 & 0.4145 \\
C$+$P specialist & 0.4960 & 0.4323 & 0.5074 & 0.4102 \\
\midrule
evidence dropout & 0.5082 & \textbf{0.4659} & \textbf{0.5115} & \textbf{0.4169} \\
\bottomrule
\end{tabular}
\end{small}
\end{center}
\vskip -0.1in
\end{table}

\begin{figure*}[t]
\centering
\includegraphics[width=\textwidth]{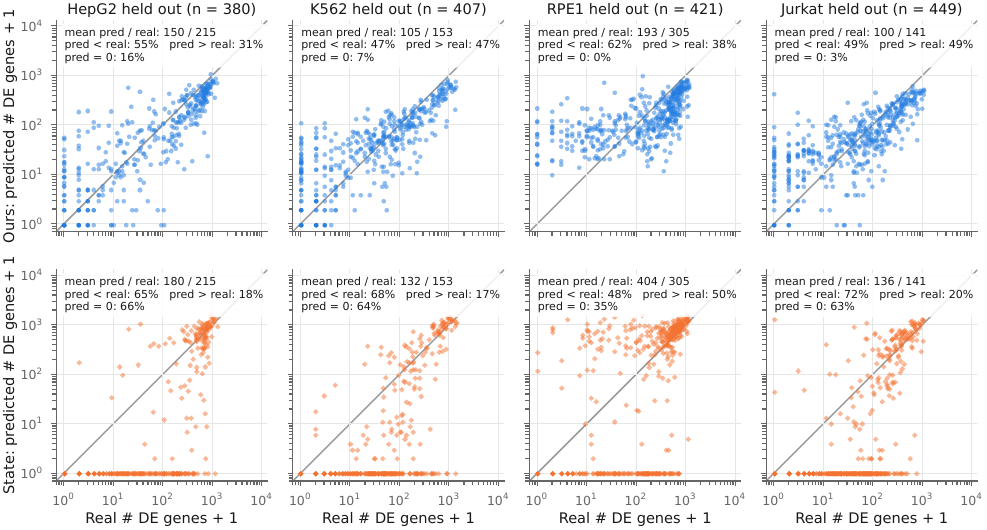}
\caption{Predicted against measured number of significant differentially
expressed genes, one point per perturbation, $\log$--$\log$ on
$\text{count}+1$. \modelname{} (top) is spread around the diagonal and
under-calls on average; the compared model (bottom) is bimodal, predicting
zero genes for most perturbations and of order $10^3$ for the rest. The fitted
condition means behind these two rows differ far less than the rows do.}
\label{fig:degcal}
\end{figure*}

\begin{figure}[t]
\centering
\includegraphics[width=\columnwidth]{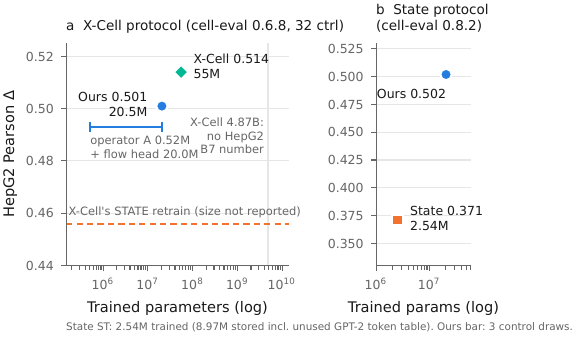}
\caption{Trained parameters against HepG2 \pd{}. (a) The private model's own
protocol, the only one with numbers for all three model families;
\modelname{} loses to it here. (b) The released foundation model's protocol,
which cannot be compared with (a). Counts exclude parameters that never
received a gradient.}
\label{fig:size}
\end{figure}

\begin{figure*}[t]
\centering
\includegraphics[width=\textwidth]{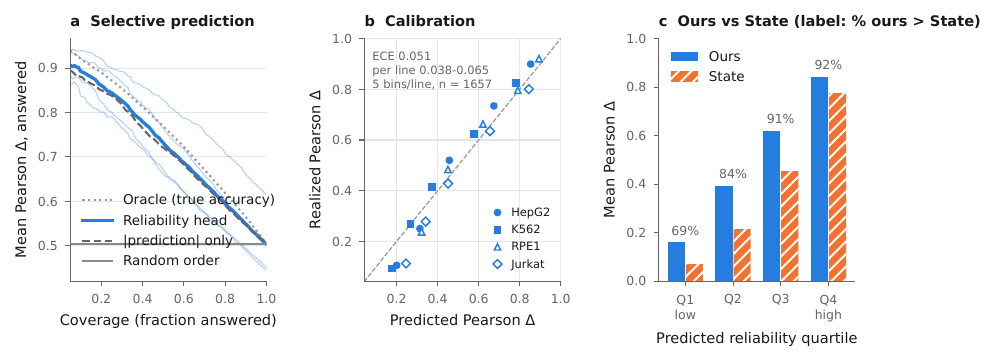}
\caption{\textbf{The model knows where it is weak.} (a) Mean realised \pd{}
of the answered queries as coverage falls, answering in order of predicted
reliability, against an oracle that orders by true accuracy and against
random order; thin lines are the four held-out cell lines. The dashed line
is the single feature $\|\hat\mu\|$, which recovers most of the head's
ordering on its own. (b) Calibration: mean predicted against mean realised
\pd{} in five equal-size bins per line. Every line's lowest bin sits
\emph{below} the diagonal --- the head is over-confident on exactly the
queries a gate should reject --- and the upper bins sit above it.
(c) Mean \pd{} for \modelname{} and the compared model within each quartile
of predicted reliability, labelled with the share of queries we win. The
compared model's wins concentrate in the queries the head already flags.}
\label{fig:reliability}
\end{figure*}

\section{Full benchmark comparisons}
\label{app:bench}

\Cref{sec:res:unseen,sec:res:breadth} quote only the strongest competitor per
column. This appendix gives every method either benchmark publishes, on every
dataset and metric, so that a reader can check the selection rather than take
it on trust: \cref{tab:systema-full} for Systema and
\cref{tab:spb-pearsondistance,tab:spb-mse,tab:spb-edistance,tab:spb-symkldiv,tab:spb-wasserstein}
for scPerturBench, one table per metric. Both tables include the rows on which
we lose.

\subsection{Comparison}
\label{app:bench:gate}

Quoting another paper's numbers beside our own is only sound if both were
produced by the same scorer on the same splits. We check that by reproducing
each benchmark's \emph{parameter-free} reference arm --- one whose value
depends on the data build, the split and the metric code, and on nothing
else --- and comparing it with the published value.

On Systema the reference arm is the perturbed mean. Our reproduction matches
the published value to two decimal places on all four datasets ($0.549$
against $0.55$, $0.321$ against $0.32$, $0.704$ against $0.70$, $0.486$
against $0.49$), and the test-set sizes match exactly ($1{,}059$, $1{,}362$,
$63$ and $108$ perturbation--seed pairs). Both rows are printed in
\cref{tab:systema-full} so the check is visible in the table itself.

\subsection{Systema: all published methods}
\label{app:bench:systema}

\Cref{tab:systema-full} is the complete version of \cref{tab:systema}. We
lead on every column of every dataset except two: $\Delta_{20}$ on Norman,
where GEARS reports $0.59$ against our $0.579$, and centroid accuracy on
Adamson, the tie noted above. The margin is widest on
the perturbation-referenced metrics, which is the point of including them: a
constant vector scores near zero there by construction, which is why the
perturbed mean sits at $0.00$--$0.10$ while reaching $0.32$--$0.70$ on the
control-referenced column.

\begin{table*}[t]
\caption{\textbf{Systema benchmark, every published method.} Unseen single-gene
perturbations, GEARS \texttt{simulation} split, mean over seeds $1$--$3$. Competitor rows are
quoted from the source publication (Fig.~1c, 4c and 5c); our reproduction of the
benchmark's parameter-free \emph{Perturbed mean} arm matches the published value to two
decimal places on all four datasets, with identical test-set counts, so the scores sit on
one scale. Quoted values carry that work's precision --- two decimals, and centroid
accuracies read from bar charts at ${\pm}0.01$ --- so margins at that scale are not
margins, and no paired test is possible against them. \pd{}$_{\text{pert}}$ references each
prediction to the mean of the training-perturbation centroids rather than to control, which
removes the predict-the-mean degeneracy. \textbf{Bold} marks the best value in a column
within a dataset; it is withheld where the gap is inside the quoted precision.
Task: unseen perturbation (\cref{tab:tasks}).}
\label{tab:systema-full}
\vskip 0.1in
\begin{center}\begin{footnotesize}
\begin{tabular}{@{}l r r r r r@{}}
\toprule
 & \pd{} $\uparrow$ & $\Delta_{20}$ $\uparrow$ & \pd{}$_{\text{pert}}$ $\uparrow$ & $\Delta_{20,\text{pert}}$ $\uparrow$ & centroid acc. $\uparrow$ \\
\midrule
\multicolumn{6}{@{}l}{\emph{Replogle RPE1}} \\
CPA & 0.10 & 0.21 & 0.08 & $-0.32$ & 0.50 \\
GEARS & 0.48 & 0.55 & 0.19 & $-0.00$ & 0.59 \\
scGPT & 0.52 & 0.66 & 0.08 & 0.21 & 0.52 \\
scGPT (fine-tuned) & 0.51 & 0.66 & 0.13 & 0.21 & 0.55 \\
Perturbed mean & 0.55 & 0.62 & 0.08 & $-0.31$ & 0.50 \\
\quad \emph{same, our pipeline} & 0.549 & 0.621 & 0.076 & $-0.307$ & 0.501 \\
\modelname{} & \textbf{0.599} & \textbf{0.752} & \textbf{0.391} & \textbf{0.474} & \textbf{0.696} \\
\midrule
\multicolumn{6}{@{}l}{\emph{Replogle K562 (genome-wide)}} \\
CPA & 0.06 & 0.07 & 0.05 & $-0.21$ & 0.49 \\
GEARS & 0.22 & 0.31 & 0.00 & 0.00 & 0.50 \\
scGPT & 0.29 & 0.46 & 0.03 & 0.34 & 0.53 \\
scGPT (fine-tuned) & 0.27 & 0.43 & 0.06 & 0.32 & 0.57 \\
Perturbed mean & 0.32 & 0.41 & 0.06 & $-0.12$ & 0.49 \\
\quad \emph{same, our pipeline} & 0.321 & 0.411 & 0.057 & $-0.118$ & 0.499 \\
\modelname{} & \textbf{0.423} & \textbf{0.615} & \textbf{0.309} & \textbf{0.506} & \textbf{0.684} \\
\midrule
\multicolumn{6}{@{}l}{\emph{Adamson}} \\
CPA & 0.02 & 0.11 & 0.01 & $-0.31$ & 0.46 \\
GEARS & 0.65 & 0.72 & 0.13 & 0.03 & 0.49 \\
scGPT & 0.69 & 0.77 & 0.13 & 0.36 & 0.51 \\
scGPT (fine-tuned) & 0.62 & 0.79 & 0.16 & 0.51 & 0.60 \\
Perturbed mean & 0.70 & 0.73 & 0.00 & 0.09 & 0.45 \\
\quad \emph{same, our pipeline} & 0.704 & 0.730 & 0.003 & 0.087 & 0.450 \\
\modelname{} & \textbf{0.734} & \textbf{0.810} & \textbf{0.330} & \textbf{0.529} & 0.598 \\
\midrule
\multicolumn{6}{@{}l}{\emph{Norman (single-gene test perturbations)}} \\
CPA & 0.21 & 0.34 & 0.15 & $-0.17$ & 0.54 \\
GEARS & 0.41 & \textbf{0.59} & 0.16 & 0.07 & 0.61 \\
scGPT & 0.40 & 0.44 & 0.14 & $-0.01$ & 0.62 \\
scGPT (fine-tuned) & 0.36 & 0.47 & 0.11 & 0.10 & 0.63 \\
Perturbed mean & 0.49 & 0.52 & 0.10 & $-0.17$ & 0.50 \\
\quad \emph{same, our pipeline} & 0.486 & 0.520 & 0.102 & $-0.168$ & 0.490 \\
\modelname{} & \textbf{0.517} & 0.579 & \textbf{0.265} & \textbf{0.194} & \textbf{0.673} \\
\bottomrule
\end{tabular}\end{footnotesize}\end{center}
\vskip -0.1in
\end{table*}

\begin{table*}[t]
\caption{\textbf{scPerturBench: PCC$\Delta$ $\uparrow$, every published method.}
Unseen single perturbations, top-$100$ differentially expressed genes, test split, mean
over seeds $1$--$3$ and over the perturbations common to all $16$ methods ($n$ in the last row).
Published rows are that benchmark's own released per-perturbation scores
(\texttt{bm2-lab/scPerturBench} at commit \texttt{63fd9b9}), so every method here was
scored by one implementation on one set of splits; our two arms were scored by a port of
it, whose agreement is quantified in \cref{app:bench:gate}. Nothing is tuned per dataset.
\textbf{Bold} marks the best value in a column, at the precision shown.
Task: unseen perturbation (\cref{tab:tasks}).}
\label{tab:spb-pearsondistance}
\vskip 0.1in
\begin{center}\begin{footnotesize}
\begin{tabular}{@{}l rrrrrrr@{}}
\toprule
 & Adam. & Frang. & Papal. & Repl.7 & Repl.8 & TianA & TianI \\
\midrule
Control mean & 0.042 & 0.056 & 0.095 & 0.092 & 0.098 & 0.070 & 0.071 \\
MLP & 0.181 & 0.110 & 0.110 & 0.359 & 0.328 & 0.349 & 0.165 \\
Ridge & 0.461 & 0.328 & 0.258 & 0.542 & 0.564 & 0.479 & 0.468 \\
Linear model & 0.521 & 0.393 & 0.245 & 0.543 & 0.568 & 0.581 & 0.528 \\
Train mean & 0.575 & 0.353 & 0.281 & 0.540 & 0.565 & 0.602 & 0.520 \\
\midrule
GEARS & 0.517 & 0.293 & 0.437 & 0.506 & 0.541 & 0.473 & 0.425 \\
AttentionPert & 0.559 & 0.286 & 0.325 & 0.426 & 0.417 & 0.481 & 0.318 \\
GenePert & 0.590 & 0.379 & 0.304 & 0.545 & \textbf{0.571} & 0.592 & 0.520 \\
bioLord & 0.542 & 0.353 & 0.123 & 0.545 & 0.565 & 0.578 & 0.507 \\
scouter & 0.559 & 0.408 & 0.535 & 0.532 & 0.565 & 0.607 & 0.500 \\
scGPT & 0.658 & \textbf{0.601} & 0.225 & 0.440 & 0.462 & 0.665 & 0.620 \\
scFoundation & 0.443 & 0.101 & 0.248 & 0.321 & 0.300 & 0.386 & 0.138 \\
scELMo & 0.536 & 0.320 & 0.464 & 0.511 & 0.540 & 0.496 & 0.449 \\
GeneCompass & 0.555 & 0.290 & 0.391 & 0.512 & 0.531 & 0.513 & 0.440 \\
\midrule
\modelname{} (no flow) & 0.696 & 0.589 & 0.539 & 0.563 & 0.549 & \textbf{0.709} & 0.778 \\
\modelname{} & \textbf{0.696} & 0.589 & \textbf{0.539} & \textbf{0.563} & 0.549 & 0.707 & \textbf{0.778} \\
\midrule
$n$ (perturbations $\times$ seeds) & 45 & 93 & 15 & 40 & 12 & 57 & 108 \\
\bottomrule
\end{tabular}\end{footnotesize}\end{center}
\vskip -0.1in
\end{table*}

\begin{table*}[t]
\caption{\textbf{scPerturBench: MSE $\downarrow$, every published method.}
Unseen single perturbations, top-$100$ differentially expressed genes, test split, mean
over seeds $1$--$3$ and over the perturbations common to all $16$ methods ($n$ in the last row).
Published rows are that benchmark's own released per-perturbation scores
(\texttt{bm2-lab/scPerturBench} at commit \texttt{63fd9b9}), so every method here was
scored by one implementation on one set of splits; our two arms were scored by a port of
it, whose agreement is quantified in \cref{app:bench:gate}. Nothing is tuned per dataset.
\textbf{Bold} marks the best value in a column, at the precision shown.
Task: unseen perturbation (\cref{tab:tasks}).}
\label{tab:spb-mse}
\vskip 0.1in
\begin{center}\begin{footnotesize}
\begin{tabular}{@{}l rrrrrrr@{}}
\toprule
 & Adam. & Frang. & Papal. & Repl.7 & Repl.8 & TianA & TianI \\
\midrule
Control mean & 0.0733 & 0.0112 & 0.0647 & 0.2972 & 0.1715 & 0.0203 & 0.0057 \\
MLP & 0.3966 & 0.0697 & 0.2441 & 0.3999 & 0.3153 & 0.0918 & 0.0402 \\
Ridge & 0.0553 & 0.0090 & 0.0619 & 0.2188 & 0.1252 & 0.0148 & 0.0041 \\
Linear model & 0.0485 & 0.0095 & 0.0627 & 0.2188 & 0.1258 & 0.0125 & 0.0036 \\
Train mean & 0.0502 & 0.0098 & 0.0616 & 0.2192 & 0.1256 & 0.0118 & 0.0037 \\
\midrule
GEARS & 0.0486 & 0.0099 & 0.0629 & 0.3265 & 0.1965 & 0.0143 & 0.0043 \\
AttentionPert & 0.0455 & 0.0078 & 0.1502 & 0.2868 & 0.1449 & 0.0142 & 0.0059 \\
GenePert & 0.0506 & 0.0089 & 0.0610 & 0.2182 & 0.1255 & 0.0122 & 0.0037 \\
bioLord & 0.0468 & 0.0090 & 0.4978 & 0.2190 & 0.1266 & 0.0126 & 0.0037 \\
scouter & 0.0444 & 0.0093 & 0.0594 & 0.2211 & 0.1263 & 0.0129 & 0.0053 \\
scGPT & 0.0485 & 0.0086 & \textbf{0.0586} & 0.2640 & 0.1494 & \textbf{0.0115} & 0.0032 \\
scFoundation & 0.0512 & 0.0579 & 0.0748 & \textbf{0.0576} & \textbf{0.0440} & 0.0413 & 0.0278 \\
scELMo & 0.0461 & 0.0096 & 0.0617 & 0.3273 & 0.2037 & 0.0133 & 0.0043 \\
GeneCompass & 0.0464 & 0.0103 & 0.0618 & 0.3158 & 0.2024 & 0.0148 & 0.0043 \\
\midrule
\modelname{} (no flow) & 0.0380 & 0.0074 & 0.0596 & 0.2134 & 0.1312 & 0.0117 & 0.0029 \\
\modelname{} & \textbf{0.0380} & \textbf{0.0074} & 0.0596 & 0.2134 & 0.1312 & 0.0117 & \textbf{0.0029} \\
\midrule
$n$ (perturbations $\times$ seeds) & 45 & 93 & 15 & 40 & 12 & 57 & 108 \\
\bottomrule
\end{tabular}\end{footnotesize}\end{center}
\vskip -0.1in
\end{table*}

\begin{table*}[t]
\caption{\textbf{scPerturBench: E-distance $\downarrow$, every published method.}
Unseen single perturbations, top-$100$ differentially expressed genes, test split, mean
over seeds $1$--$3$ and over the perturbations common to all $16$ methods ($n$ in the last row).
Published rows are that benchmark's own released per-perturbation scores
(\texttt{bm2-lab/scPerturBench} at commit \texttt{63fd9b9}), so every method here was
scored by one implementation on one set of splits; our two arms were scored by a port of
it, whose agreement is quantified in \cref{app:bench:gate}. Nothing is tuned per dataset.
\textbf{Bold} marks the best value in a column, at the precision shown.
Task: unseen perturbation (\cref{tab:tasks}).}
\label{tab:spb-edistance}
\vskip 0.1in
\begin{center}\begin{footnotesize}
\begin{tabular}{@{}l rrrrrrr@{}}
\toprule
 & Adam. & Frang. & Papal. & Repl.7 & Repl.8 & TianA & TianI \\
\midrule
Control mean & 1.024 & 0.232 & 0.812 & 3.385 & 2.216 & 0.314 & 0.175 \\
MLP & 4.424 & 1.051 & 3.183 & 4.279 & 3.658 & 1.605 & 0.942 \\
Ridge & 0.819 & 0.205 & 0.787 & 2.668 & 1.698 & 0.250 & 0.137 \\
Linear model & 0.727 & 0.208 & 0.831 & 2.658 & 1.706 & 0.224 & 0.128 \\
Train mean & 0.757 & 0.213 & 0.786 & 2.663 & 1.700 & \textbf{0.217} & 0.129 \\
\midrule
GEARS & 0.752 & 0.197 & 0.745 & 3.873 & 2.603 & 0.266 & 0.139 \\
AttentionPert & \textbf{0.685} & 0.178 & 1.892 & 3.470 & 1.982 & 0.287 & 0.179 \\
GenePert & 0.756 & 0.203 & 0.773 & 2.655 & \textbf{1.696} & 0.220 & 0.130 \\
bioLord & 0.715 & 0.204 & 5.930 & 2.667 & 1.714 & 0.225 & 0.130 \\
scouter & 2.316 & 2.600 & 2.319 & 6.308 & 4.181 & 1.748 & 1.398 \\
scGPT & 2.585 & 2.557 & 2.026 & 5.369 & 3.552 & 1.863 & 1.343 \\
scFoundation & 2.008 & 3.035 & 1.785 & \textbf{1.976} & 1.912 & 1.559 & 1.158 \\
scELMo & 0.720 & 0.198 & \textbf{0.734} & 3.884 & 2.685 & 0.262 & 0.139 \\
GeneCompass & 0.711 & 0.202 & 0.741 & 3.772 & 2.664 & 0.266 & 0.139 \\
\midrule
\modelname{} (no flow) & 0.860 & 0.166 & 0.885 & 4.021 & 2.166 & 0.283 & 0.123 \\
\modelname{} & 0.809 & \textbf{0.162} & 0.842 & 3.800 & 2.058 & 0.246 & \textbf{0.106} \\
\midrule
$n$ (perturbations $\times$ seeds) & 45 & 93 & 15 & 40 & 12 & 57 & 108 \\
\bottomrule
\end{tabular}\end{footnotesize}\end{center}
\vskip -0.1in
\end{table*}

\begin{table*}[t]
\caption{\textbf{scPerturBench: symmetric KL $\downarrow$, every published method.}
Unseen single perturbations, top-$100$ differentially expressed genes, test split, mean
over seeds $1$--$3$ and over the perturbations common to all $16$ methods ($n$ in the last row).
Published rows are that benchmark's own released per-perturbation scores
(\texttt{bm2-lab/scPerturBench} at commit \texttt{63fd9b9}), so every method here was
scored by one implementation on one set of splits; our two arms were scored by a port of
it, whose agreement is quantified in \cref{app:bench:gate}. Nothing is tuned per dataset.
\textbf{Bold} marks the best value in a column, at the precision shown.
Task: unseen perturbation (\cref{tab:tasks}).}
\label{tab:spb-symkldiv}
\vskip 0.1in
\begin{center}\begin{footnotesize}
\begin{tabular}{@{}l rrrrrrr@{}}
\toprule
 & Adam. & Frang. & Papal. & Repl.7 & Repl.8 & TianA & TianI \\
\midrule
Control mean & 26.01 & 41.32 & 36.40 & 31.73 & 40.40 & 40.61 & 43.15 \\
MLP & 26.52 & 41.37 & 37.88 & 31.70 & 40.42 & 40.61 & 43.13 \\
Ridge & 25.96 & 41.32 & 36.39 & 31.78 & 40.39 & 40.59 & 43.14 \\
Linear model & 25.93 & 41.32 & 36.41 & 31.72 & 40.39 & 40.59 & 43.14 \\
Train mean & 25.95 & 41.32 & 36.38 & 31.71 & 40.39 & 40.59 & 43.14 \\
\midrule
GEARS & 25.95 & 41.33 & 36.62 & 36.42 & 41.15 & 42.17 & 43.20 \\
AttentionPert & 25.90 & 41.35 & 37.24 & 33.44 & 40.97 & 43.10 & 43.52 \\
GenePert & 25.95 & 41.32 & 36.38 & 31.73 & 40.39 & 40.60 & 43.14 \\
bioLord & 25.94 & 41.33 & 37.57 & 31.72 & 40.39 & 40.60 & 43.14 \\
scouter & 25.88 & 35.76 & \textbf{34.26} & 30.49 & 33.53 & 36.99 & 41.84 \\
scGPT & \textbf{25.73} & \textbf{33.01} & 35.44 & \textbf{28.77} & \textbf{32.51} & \textbf{36.51} & \textbf{38.47} \\
scFoundation & 27.23 & 42.61 & 34.87 & 31.09 & 38.46 & 40.45 & 43.53 \\
scELMo & 25.94 & 41.32 & 36.41 & 35.48 & 41.12 & 42.20 & 43.23 \\
GeneCompass & 25.93 & 41.31 & 36.50 & 33.91 & 40.32 & 43.60 & 43.27 \\
\midrule
\modelname{} (no flow) & 26.75 & 41.52 & 36.24 & 33.70 & 41.13 & 41.93 & 42.55 \\
\modelname{} & 26.56 & 41.61 & 36.44 & 34.86 & 41.17 & 43.17 & 42.80 \\
\midrule
$n$ (perturbations $\times$ seeds) & 45 & 93 & 15 & 40 & 12 & 57 & 108 \\
\bottomrule
\end{tabular}\end{footnotesize}\end{center}
\vskip -0.1in
\end{table*}

\begin{table*}[t]
\caption{\textbf{scPerturBench: Wasserstein $\downarrow$, every published method.}
Unseen single perturbations, top-$100$ differentially expressed genes, test split, mean
over seeds $1$--$3$ and over the perturbations common to all $16$ methods ($n$ in the last row).
Published rows are that benchmark's own released per-perturbation scores
(\texttt{bm2-lab/scPerturBench} at commit \texttt{63fd9b9}), so every method here was
scored by one implementation on one set of splits; our two arms were scored by a port of
it, whose agreement is quantified in \cref{app:bench:gate}. Nothing is tuned per dataset.
\textbf{Bold} marks the best value in a column, at the precision shown.
Task: unseen perturbation (\cref{tab:tasks}).}
\label{tab:spb-wasserstein}
\vskip 0.1in
\begin{center}\begin{footnotesize}
\begin{tabular}{@{}l rrrrrrr@{}}
\toprule
 & Adam. & Frang. & Papal. & Repl.7 & Repl.8 & TianA & TianI \\
\midrule
Control mean & 39.3 & 34.9 & 36.0 & 114.2 & 80.8 & 26.1 & 13.5 \\
MLP & 72.7 & 41.3 & 55.2 & 124.6 & 95.2 & 33.8 & 17.4 \\
Ridge & 37.4 & 34.7 & 35.7 & 106.1 & 75.7 & 25.5 & 13.4 \\
Linear model & 36.7 & 34.7 & 35.8 & 106.2 & 78.2 & 25.2 & 13.3 \\
Train mean & 36.8 & 34.8 & 35.6 & 106.2 & 75.9 & 25.1 & 13.4 \\
\midrule
GEARS & 34.0 & 33.4 & 33.0 & 114.1 & 83.6 & 23.9 & 12.8 \\
AttentionPert & 33.7 & 33.2 & 42.5 & 110.2 & 78.1 & 23.8 & 13.0 \\
GenePert & 36.9 & 34.7 & 35.6 & 106.1 & 78.1 & 25.2 & 13.3 \\
bioLord & 36.5 & 34.7 & 81.7 & 106.1 & 76.0 & 25.2 & 13.3 \\
scouter & \textbf{23.2} & 19.9 & \textbf{23.3} & 61.8 & 39.7 & \textbf{16.4} & 8.2 \\
scGPT & 24.1 & \textbf{19.8} & 23.6 & 67.9 & 44.5 & 16.5 & \textbf{7.9} \\
scFoundation & 24.1 & 25.0 & 23.9 & \textbf{19.0} & \textbf{20.1} & 19.9 & 10.4 \\
scELMo & 33.8 & 33.4 & 32.9 & 114.4 & 82.3 & 23.8 & 12.8 \\
GeneCompass & 33.9 & 33.5 & 32.8 & 113.2 & 82.2 & 24.0 & 12.8 \\
\midrule
\modelname{} (no flow) & 27.9 & 32.0 & 28.6 & 65.4 & 47.2 & 20.6 & 10.2 \\
\modelname{} & 28.3 & 32.8 & 29.2 & 66.4 & 48.4 & 22.2 & 10.9 \\
\midrule
$n$ (perturbations $\times$ seeds) & 45 & 93 & 15 & 40 & 12 & 57 & 108 \\
\bottomrule
\end{tabular}\end{footnotesize}\end{center}
\vskip -0.1in
\end{table*}

\end{document}